\documentclass[10pt,twocolumn,letterpaper]{article}
\usepackage[pagenumbers]{cvpr}
\usepackage{array}
\usepackage{flushend}
\usepackage{placeins}
\usepackage{colortbl}
\usepackage{textcomp}
\ifdefined\XeTeXversion
  \usepackage[OT1]{fontenc}
\fi
\newcommand{\heading}[1]{\paragraph{#1.}}
\newcommand{\encoder}{\mathcal{E}}
\newcommand{\decoder}{\mathcal{D}}
\newcommand{\proxyworst}[1]{\colorbox[gray]{0.89}{#1}}
\newcommand{\singlewindowproxyrows}{%
    RGB & \textbf{23.50} & \textbf{0.8065} & \textbf{563.03} & \textbf{0.0916} & \textbf{0.8004} & \underline{89.65} \\
    White & 23.37 & 0.8025 & 599.40 & 0.0945 & 0.7988 & 85.93 \\
    Depth & \underline{23.40} & 0.8035 & 583.44 & 0.0932 & \underline{0.7995} & 84.53 \\
    Normal & 23.39 & \underline{0.8049} & \underline{579.93} & \underline{0.0922} & 0.7983 & \textbf{95.82} \\
    Robot-only & \proxyworst{23.05} & \proxyworst{0.7919} & \proxyworst{690.11} & \proxyworst{0.1022} & \proxyworst{0.7974} & \proxyworst{81.57} \\%
}

\AddToHook{cmd/@maketitle/after}{\vspace{-11pt}}


\newcommand{\methodname}{CoSiT}
\newcommand{\methodslogan}{\textbf{Co}nstruct, \textbf{Si}mulate, and \textbf{T}ransfer}
\newcommand{\oursmodel}{\textbf{\methodname{} (ours)}}
\newcommand{\papertitle}{\methodname{}: Construct, Simulate, and Transfer\\for Real-to-Sim-to-Real Robot Manipulation}

\newcommand{\paperauthors}{%
  Yongwei Chen\textsuperscript{1}\qquad
  Zexin He\textsuperscript{1}\qquad
  Zhi Hou\textsuperscript{2}\qquad
  Xingang Pan\textsuperscript{1}}
\newcommand{\paperaffiliations}{%
  \textsuperscript{1}S-Lab, Nanyang Technological University\qquad
  \textsuperscript{2}ACE Robotics}
\author{\paperauthors\\[4pt]\normalsize\paperaffiliations}
\newcommand{\pdfauthornames}{Yongwei Chen, Zexin He, Zhi Hou, Xingang Pan}

\definecolor{linkblue}{rgb}{0.14,0.35,0.54}
\usepackage[breaklinks,colorlinks,allcolors=linkblue]{hyperref}
\hypersetup{hidelinks}
\hypersetup{
  pdftitle={CoSiT: Construct, Simulate, and Transfer for Real-to-Sim-to-Real Robot Manipulation},
  pdfauthor={\pdfauthornames}
}
\title{\papertitle}
\begin{document}
\maketitle
\suppressfloats[t]%
\begin{figure}[t]
    \centering
    \includegraphics[width=\columnwidth]{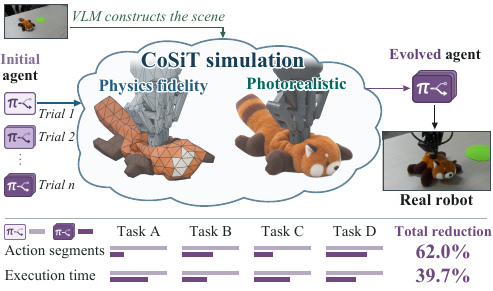}
    \par\vspace{-4pt}
    \caption{\textbf{Overview of \methodname{} (Construct, Simulate, and Transfer).}
    A VLM constructs a physical scene from a real image or video.
    In our simulation environment, which combines physical fidelity with photorealistic rendering, the \emph{initial agent} evolves by building a record of what works and what fails over multiple trials.
    After the simulated trials, we deploy the \emph{evolved agent} on the real robot, where it generates each action from live observations and its trial record.
    Across the four tasks, runs with the record (dark bars) used 62.0\% fewer action segments and 39.7\% less active execution time in total than runs without it (light bars), as also reported in Table~\ref{tab:agent-sim-to-real}.}
    \label{fig:teaser}
    \vspace{-2pt}
\end{figure}

\newcommand*{\projectpagelink}[2]{\href{#1#2}{\mbox{#1}\allowbreak#2}}
\begin{abstract}
Real-world trial and error is costly, limiting opportunities for robots to acquire experience.
We present \methodname{}, a real-to-sim-to-real framework in which an agent policy evolves through varied simulated trials and uses the resulting trial record to act on the real robot.
At the core of \methodname{} is a simulation system that combines physical fidelity with photorealistic rendering.
A vision-language agent writes code to construct a 3D scene from a visual observation of the real world.
A physics engine simulates robot--object interactions, which we render as physical proxy videos using simplified geometry and materials.
To make these proxy videos photorealistic, we curate 3,944 paired real and simulated episodes to train and evaluate an autoregressive video diffusion renderer.
On the test set of 191 episodes, \methodname{} outperforms all four baselines on all six metrics for autoregressive rollouts.
In our ablation, including robot--object interactions in the physical proxy improves video prediction fidelity, reducing LPIPS by 10.4\% relative to a proxy that shows only robot motion.
To test whether experience gained in \methodname{} improves real-robot execution, we deploy the same fixed policy on four tasks with and without its simulation trial record. Using the record reduced the total number of action segments by 62.0\% and total active execution time by 39.7\%. Project page: \projectpagelink{https://cyw-3d.github.io/}{projects/CoSiT/}.
\end{abstract}

\vspace{-6pt}
\section{Introduction}
\label{sec:intro}
\looseness=1
Vision-language-action (VLA) models~\cite{zitkovich2023rt2,kim2025openvla,black2025pi0,physicalintelligence2025pi05,nvidia2025gr00tn1}, world action models (WAMs)~\cite{ye2026dreamzero,yuan2026fastwam,nvidia2026cosmos3,kim2026cosmospolicy,li2026lingbotva}, and LLM/VLM-based robot agents~\cite{liang2023codeaspolicies,huang2023voxposer,chen2024roboscript,fu2026capx} now support a wide range of real-world manipulation tasks.
However, testing and adaptation in new settings~\cite{liu2023reflect,atreya2025roboarena} require costly trials on real robots~\cite{guo2026vlaw,li2025simpler}, limiting how many strategies a policy can try. A policy could explore alternatives in a simulated replica of the scene~\cite{liu2026simpact} and use that experience on the real robot.
Yet inaccurate contact dynamics can make a grasp succeed in simulation when it would fail on the real robot~\cite{peng2018dynamicsrandomization,li2025simpler}. Even when the outcomes match, visual differences can make it hard for the policy to recognize what happened and decide what to do next~\cite{tobin2017domainrandomization,li2025simpler}.

Two common approaches are action-conditioned video generation~\cite{guo2026ctrlworld,gigaworld2026roadmap} and physics-based simulation~\cite{todorov2012mujoco,zhang2026robosnap,ranawaka2026simfoundry}.
Action-conditioned video models predict future observations from visual history and robot actions, producing realistic imagery without explicit 3D scene construction~\cite{finn2016videoprediction,guo2026ctrlworld,gigaworld2026roadmap}.
However, visual realism does not guarantee physical fidelity: generated videos may depict inconsistent object motion or contact, potentially altering whether an interaction appears to succeed or fail, particularly in contact-rich manipulation~\cite{guo2026vlaw,shang2026worldarena}.
Physics-based simulators instead use explicit scene geometry and physical parameters to compute object motion and contact~\cite{todorov2012mujoco,ranawaka2026simfoundry,zhang2026robosnap}.
Scanning, asset retrieval, and agentic reconstruction reduce the effort required to build simulated scenes~\cite{torne2024rialto,dai2025cousins,chen2026agenticreal2sim}, but accurately matching real-world geometry, dynamics, and appearance remains challenging~\cite{chen2026agenticreal2sim,li2025simpler}.
Even with this effort, discrepancies between rendered and real observations can limit policy evaluation and transfer~\cite{li2025simpler,huang2026roborender}.
These complementary strengths and limitations motivate separating physical simulation from visual rendering, combining physically grounded interactions with photorealistic observations while keeping scene construction simple.

To this end, we introduce \methodname{}, a real-to-sim-to-real framework organized around three stages: \emph{\methodslogan{}}.
The policy tests different strategies in simulation, records their outcomes, and uses that trial record as context when acting on the real robot.
Within the simulator, \emph{a vision-language agent constructs} simplified physical proxies from real images or videos, \emph{a physics engine simulates} robot interactions, and \emph{a video diffusion renderer generates} photorealistic external and wrist observations, as shown in Fig.~\ref{fig:method:pipeline}.
We build aligned real--simulation video pairs from DROID recordings~\cite{khazatsky2024droid} to train the renderer (Sec.~\ref{sec:dataset}).
For long autoregressive rollouts, the renderer stores previously generated frames in a multi-level memory~\cite{gigaworld2026roadmap,yuan2026helios}, compressing older frames more heavily than recent ones. The upsampled first frame serves as a fixed appearance reference throughout the rollout.

On our test set of 191 episodes, \methodname{} outperforms all four baselines on all six metrics for full autoregressive rollouts.
In our ablation, including robot--object interactions in the physical RGB proxy reduces LPIPS by 10.4\% relative to a proxy that shows only robot motion (Table~\ref{tab:ablation-on-condition}).
To test whether experience gained in the simulator helps on the real robot, we deploy the same vision-language model (VLM) agent with and without its trial record. The record includes successful strategies, failed attempts, and ways to recover. Across four tasks, the total number of action segments fell by 62.0\% and total active execution time by 39.7\% when the agent used the record.

We summarize our contributions as follows:
\begin{itemize}
    \setlength{\itemsep}{3pt plus 1pt minus 1pt}
    \item We introduce \methodname{}, a real-to-sim-to-real framework in which a fixed policy explores strategies in simulated replicas of real scenes and uses the record of its own trials as context on the real robot. On all four real-robot tasks, the policy used fewer action segments and less active execution time with its trial record than without it.

    \item We curate 3,944 paired real and simulated manipulation episodes across 819 scene groups for proxy-conditioned rendering. We screen for mismatched interactions and retain both successful and failed attempts.

    \item We develop an autoregressive video renderer that uses the robot and object motion depicted in a physical proxy video to generate photorealistic external and wrist views of the simulated interaction.
\end{itemize}

\section{Related work}
\label{sec:related_works}

\heading{Real-to-Sim}
Real-to-sim methods recover articulation~\cite{jiang2022ditto}, build scan-based digital twins~\cite{torne2024rialto}, retrieve assets by affordance~\cite{dai2025cousins}, fit physical parameters to trajectories~\cite{allevato2020tunenet,chebotar2019simopt}, and reconstruct deformable objects~\cite{zhang2026softbody}.
Pipelines generate executable scenes from imagery~\cite{chen2026agenticreal2sim,luo2026scenerig,ranawaka2026simfoundry} or combine physics with Gaussian splatting~\cite{li2024robogsim,han2026re3sim,zhang2026robosnap}.
Mundo~\cite{luo2026mundo} reconstructs an editable 3D scene from images and uses a video model to render simulated interactions.
SIMPLER studies visual matching for policy evaluation~\cite{li2025simpler}.
In \methodname{}, a shared renderer handles appearance across scenes so VLM-built proxies can focus on task-relevant geometry and dynamics.

\vspace{-8pt}
\heading{World Models and Action-Conditioned Rendering}
Action-conditioned video prediction supports planning and interactive simulation~\cite{finn2016videoprediction,finn2017visualforesight,yang2024unisim}. Ctrl-World, \mbox{GigaWorld-1}, and WorldGym compare policy performance in learned simulators and on real robots~\cite{guo2026ctrlworld,gigaworld2026roadmap,quevedo2026worldgym}.
RoFacto renders commanded robot motion and learns scene responses~\cite{kim2026rofacto}.
Other renderers use simulated object motion~\cite{liu2024physgen,chen2025physgen3d}, simulated depth and robot masks~\cite{huang2026roborender}, or external simulator states~\cite{nvidia2026interactivecosmos}.
In Code World Model~\cite{chen2026codeworldmodel}, a coding agent updates the world state. A proxy video encodes the resulting sequence of states to guide video generation.
We compare full-scene RGB and robot-only proxies on identical episodes.

\vspace{-8pt}
\heading{Transferring Simulation Experience}
Sim-to-real methods randomize appearance and dynamics~\cite{tobin2017domainrandomization,peng2018dynamicsrandomization,openai2018dexterous}, use LLM-designed rewards and randomization parameters~\cite{ma2024dreureka}, or train policies on generated experience~\cite{jang2025dreamgen,guo2026vlaw}.
Language-model agents write control programs~\cite{liang2023codeaspolicies} and replan from observations or failure summaries~\cite{huang2023innermonologue,liu2023reflect}.
SIMPACT tests actions in physics simulation during planning~\cite{liu2026simpact}. RoboSimStudio refines graph policies using simulated feedback~\cite{chen2026robosimstudio}.
Closest to our setting, Real2Gym distills simulated successes and failures into procedures and recovery strategies for a fixed agent~\cite{ren2026real2gym}.
In simulation, our policy explores using proxy-conditioned external and wrist views, recording actions and outcomes. On the real robot, the same policy uses this exploration record as context. We compare completed action counts and active execution time with and without it.

\section{Dataset}
Training the video diffusion renderer requires paired videos in which a real manipulation and its simulated counterpart agree in timing, camera viewpoints, and object interactions. Public datasets such as DROID~\cite{khazatsky2024droid} provide the real recordings. We reconstruct a corresponding simulation for each episode and screen the pairs before using them to train the renderer.

\label{sec:dataset}

\subsection{Data construction}
One approach is to reconstruct the scene, estimate object states and physical parameters, and replay the recorded DROID actions~\cite{khazatsky2024droid}. These quantities are difficult to recover from video~\cite{allevato2020tunenet,jiang2025phystwin,chen2026agenticreal2sim}. Even with the same robot motion, the simulated gripper can miss an object that it grasped in the recording, giving the renderer inconsistent supervision. Iterative VLM-guided tuning can improve alignment, but repeated simulations and model queries make this approach costly at dataset scale.

We therefore replay the observed motion in Blender~\cite{Blender}. DROID~\cite{khazatsky2024droid} contains episodes recorded in shared workspaces, so we reuse scene geometry and static assets within each group. A VLM agent receives the two external views and wrist view, measured robot states, the robot URDF, and episode-specific calibration. It writes one Blender file per group, with a separate layout, animation, and camera configuration for each episode. Both completed tasks and failed attempts supply examples of how objects respond to the robot.

We reproduce robot motion by applying the recorded joint positions and observed gripper states to the URDF-based kinematic model at each source frame. Object poses and, where applicable, deformations are estimated from the real recordings and encoded as animation trajectories, using temporal interpolation and grasp-relative constraints where needed. Replaying these estimated trajectories directly avoids repeated physical-parameter tuning to reproduce the recorded interactions.

We render all three views using the corresponding camera intrinsics and extrinsics, accounting for wrist-camera motion and adjusting intrinsics to the output resolution. The rendered videos preserve the source frame correspondence, resolution, and frame rate. The agent inspects synchronized real--simulated comparisons at multiple timestamps and makes targeted revisions to geometry or motion when needed. Automated checks verify scene completeness, frame counts, resolution, and frame rate, while visual and interaction quality are assessed during data curation. Appendix~\ref{app:data-construction} describes the reconstruction procedure.

\subsection{Data curation}
\label{subsec:data-curation}
After scene-level screening, a VLM reviewer uses human-reviewed examples to compare each remaining reconstruction with its recording across all three camera views. We exclude pairs with confirmed reconstruction errors, such as a simulated grasp of an object that the real gripper missed. Episodes in which the real robot fails to complete its task remain eligible if the reconstruction faithfully reproduces the recorded interaction.

When the interaction is visible, three diagnostics guide the review. \emph{Event-timing error} compares when the same event occurs in the real and simulated videos. \emph{\mbox{Gripper--object} relative-position error} compares where the object is relative to the gripper in each view. \emph{Holding-motion coupling error} compares how that relative position changes while the object is held. Appendix~\ref{app:data-curation} defines the \mbox{three errors.}

\subsection{Data statistics}
\begin{figure}[!t]
    \centering
    \includegraphics[width=.98\columnwidth]{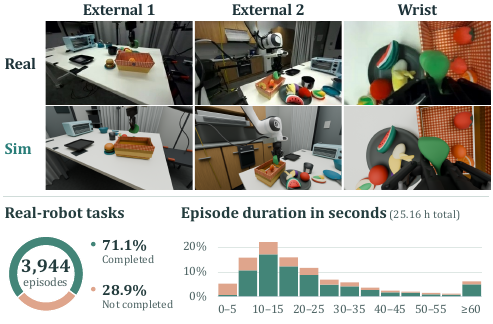}
    \par\vspace{-4pt}
    \caption{\textbf{Paired real and simulated observations and dataset statistics.}
    The top two rows show the same instant from three cameras in a real episode and its Blender reconstruction.
    The ring and bar colors show whether the real robot completed its task in the original DROID recording. Each bar shows the fraction of all episodes in a duration bin.}
    \label{fig:dataset-statistics}
    \vspace{-5pt}
\end{figure}

The final dataset (Fig.~\ref{fig:dataset-statistics}) contains 3,944 paired real--simulated manipulation episodes across 819 scene groups, comprising 1,358,436 synchronized time steps (25.16~hours). Each episode provides paired videos from two external cameras and one wrist camera. We use a scene-disjoint split with 3,753 training episodes from 778 scene groups and 191 test episodes from 41 held-out scene groups.

According to the original DROID labels, the real robot completed the intended task in 2,804 episodes (71.1\%) and did not complete it in 1,140 episodes (28.9\%).
The median duration is 17.1\,s, and 6.2\% of episodes last at least 60\,s.

\makeatletter
\renewcommand{\paragraph}{\@startsection{paragraph}{4}{\z@}%
  {7pt plus 1pt minus 1pt}{-1em}{\normalfont\normalsize\bfseries}}
\makeatother
\section{Method}
\label{sec:method}
\begin{figure*}[t]
  \centering
  \includegraphics[width=.96\textwidth]{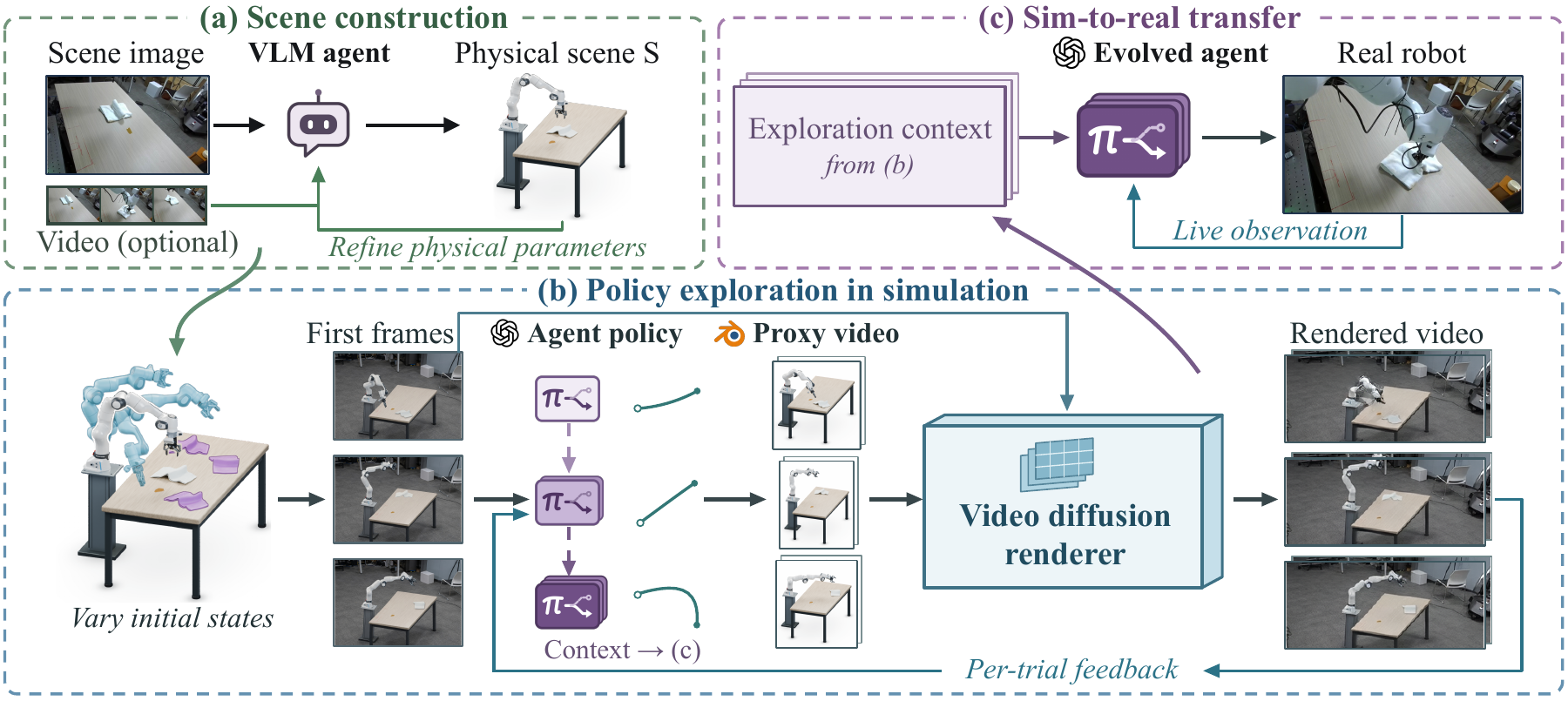}
  \par\vspace{-5pt}
  \caption{\textbf{Overview of \methodname{}.}
  (a) A VLM agent builds a physical scene~$S$ from a real image and can use recorded motion to refine the physical parameters of $S$.
  (b) The agent policy~$\pi$ explores $S$ from different initial states. A physics engine simulates actions generated by $\pi$, and a video diffusion renderer uses the resulting proxy video and first frames from an image generation model to render the next observations for $\pi$.
  (c) On the real robot, $\pi$ generates actions from live camera observations and the exploration context from~(b).}
  \label{fig:method:pipeline}
  \vspace{-5pt}
\end{figure*}

\begin{figure}[!htb]
  \centering
  \includegraphics[width=.92\columnwidth]{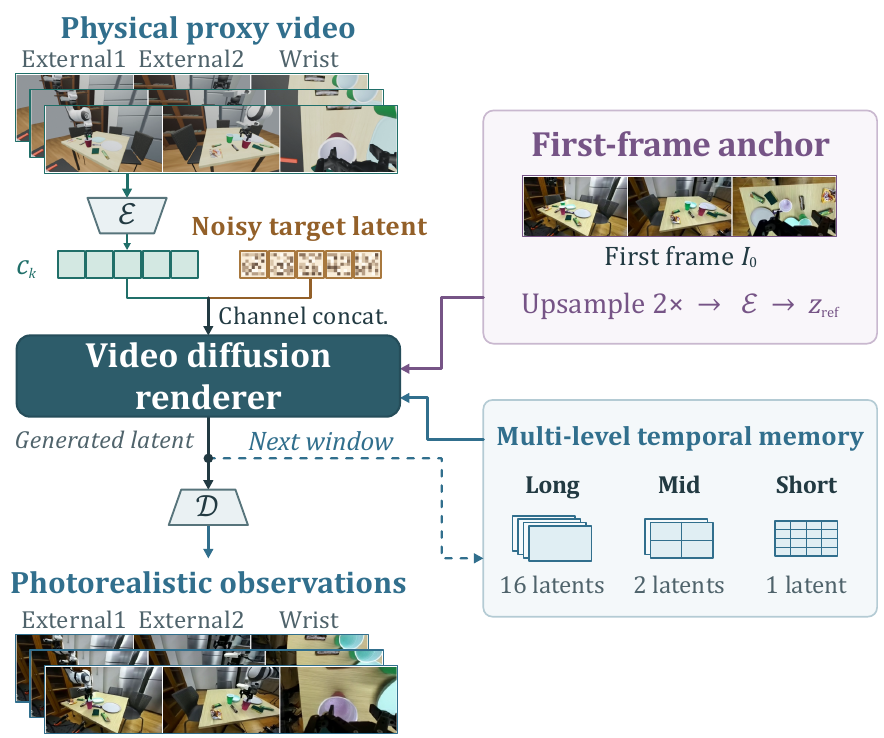}
  \par\vspace{-5pt}
  \caption{\textbf{Video rendering conditioned on a physical proxy.}
  The VAE encoder~$\encoder$ maps the physical proxy video in the top stack to the proxy latent~$c_k$. At each denoising step, we concatenate $c_k$ with the noisy target latent along the channel dimension and pass the result to the video diffusion renderer. The VAE decoder~$\decoder$ converts the generated latent into the photorealistic observations shown in the bottom stack.
  We upsample each view of the first frame~$I_0$ by a factor of two and use $\encoder$ to obtain the first-frame anchor~$z_{\mathrm{ref}}$. Across windows, $z_{\mathrm{ref}}$ stays fixed, while generated latents update the long-, mid-, and short-term levels of the multi-level temporal memory~$H_k$.}
  \label{fig:method:vdm}
  \vspace{-4pt}
\end{figure}

The three stages of \methodname{} are \emph{\methodslogan{}}. A VLM agent builds the physical scene from a real image or short video $O$, a physics engine computes the effects of robot actions, and a video model renders what the policy observes (Fig.~\ref{fig:method:pipeline}).
\begin{equation}
\label{eq:method:overview}
\begin{aligned}
    S &= \operatorname{Construct}(O), \\
    P &= \operatorname{Simulate}(S,A), \\
    \hat{V} &= \operatorname{Render}(P,I_0,H).
\end{aligned}
\end{equation}
A VLM agent constructs the physical scene $S$ using the robot URDF and camera calibration. The physics engine executes action sequence $A$ to produce a multi-view proxy video $P$. The video renderer (Fig.~\ref{fig:method:vdm}) combines $P$, fixed first-frame references $I_0$, and visual history $H$ to generate realistic external and wrist views $\hat{V}$. Across windows, the first frame anchors appearance while the history supplies recent observations.

For sim-to-real transfer, the policy explores from randomized initial states and observes the rendered feedback after each action segment. On the real robot, the same policy uses its simulation exploration record alongside live observations (Sec.~\ref{subsec:method:agent-sim-to-real}).

\subsection{VLM-guided physical scene construction}
\label{subsec:method:build-simulate}
Modular real-to-sim pipelines segment individual objects, reconstruct textured meshes, and assemble them into a simulation-ready scene~\cite{luo2026scenerig,chen2026sam3d,ranawaka2026simfoundry,zhang2026robosnap}. In \methodname{}, the downstream renderer supplies photorealistic appearance. This lets us use inexpensive convex approximations for collision detection~\cite{wei2022coacd} and focus on simplified geometry and physical parameters that determine contact outcomes.

We use a VLM agent to write scene-building code that assembles procedural object geometry and imports the robot URDF. From an image or selected video keyframes, the agent estimates object shapes and initial poses, assigns simple colors or textures, and initializes physical parameters. Rigid objects use simple collision proxies; deformable objects use representations appropriate to their interactions. With image-only input, physical parameters remain initial estimates.

When an interaction video $O$ and its recorded robot and gripper trajectories $A_{\mathrm{ref}}$ are available, we refine the initial scene $S^{(0)}$ through repeated simulation:
\begin{equation}
\label{eq:method:scene-refinement}
\begin{aligned}
    P^{(i)} &= \operatorname{Simulate}(S^{(i)},A_{\mathrm{ref}}), \\
    S^{(i+1)} &= \operatorname{Refine}(S^{(i)},P^{(i)},O).
\end{aligned}
\end{equation}
Here, $i$ indexes refinement iterations. At each iteration, the agent replays the same recorded robot motion and compares the simulated object motion and deformation with the reference video. It then adjusts the initial object poses and selected physical parameters, such as friction, mass, and stiffness, to reduce the observed discrepancies. Candidate parameters are first tested on short segments and then evaluated over the full recorded sequence.

We then fix the object models and physical parameters, while allowing initial poses and robot actions to vary across rollouts. Given robot actions, the physics engine computes how objects move and deform. We render the simulation from three views (two external and one wrist) and use the resulting proxy video $P$ as input to the video model in Sec.~\ref{subsec:method:vdm}.

\subsection{Proxy-conditioned video rendering}
\label{subsec:method:vdm}
The proxy video  $P$ represents simulated motion and interactions using simplified geometry and appearance. We formulate proxy rendering as video-to-video synthesis.

Our model translates the physical proxy into photorealistic observations, as illustrated in Fig.~\ref{fig:method:vdm}. For proxy videos, real targets, and first-frame references, we concatenate the views horizontally in the fixed order of external1, external2, and wrist, allowing the model to generate all three views jointly. For generation window $k$, a pretrained VAE encoder $\encoder$ maps the proxy $P_k$ and real target $V_k$ to latents $c_k=\encoder(P_k)$ and $z_k=\encoder(V_k)$. We concatenate the proxy latents with the noisy target latents along the channel dimension, supplying aligned motion and interaction conditions at every denoising step.

\paragraph{Multi-level temporal memory.}
Manipulation tasks often span multiple generation windows, so each new window must remain consistent with earlier observations. Retaining the full history would continually increase the context length. Following ~\cite{gigaworld2026roadmap,yuan2026helios}, we therefore adopt a fixed-size, multi-level memory $H_k$. It contains the latest 1 latent frame, the preceding 2, and the preceding 16 as short-, mid-, and long-term history, respectively. Separate patch embeddings use sizes $(1,2,2)$, $(2,4,4)$, and $(4,8,8)$ in latent time, height, and width. This retains finer detail in recent history while compressing older context.

\paragraph{First-frame anchor.}
As the rolling memory is updated with generated frames, earlier observations are gradually discarded. We therefore retain the initial multi-view reference $I_0$ as a fixed anchor during both training and inference, preserving access to the scene's initial colors, textures, and object appearance. To give this reference a larger token budget, we upsample each view independently by a factor of two in both height and width before VAE encoding:
\begin{equation}
\label{eq:method:anchor}
    z_{\mathrm{ref}} = \encoder\bigl(\operatorname{Upsample}_{2\times}(I_0)\bigr).
\end{equation}
The anchor uses the short-memory patch embedding, yielding four times as many tokens as a standard-resolution anchor. We rescale its spatial positional coordinates to align with the regular-resolution tokens. Keeping $z_{\mathrm{ref}}$ unchanged across windows provides a stable appearance reference alongside the evolving temporal memory.

\paragraph{Training and inference.}
With these conditions, we train the renderer on the paired videos from Sec.~\ref{sec:dataset} using flow matching~\cite{lipman2023flowmatching}. We mix the target latent $z_k$ with standard Gaussian noise $\epsilon$ at noise level $\tau\in[0,1]$, and train the model to predict the difference $\epsilon-z_k$:
\begin{equation}
\label{eq:method:renderer-training}
\begin{aligned}
    z_{k,\tau} &= (1-\tau)z_k + \tau\epsilon, \\
    \mathcal{L} &= \operatorname{MSE}\bigl(v_\theta(z_{k,\tau},\tau;c_k,z_{\mathrm{ref}},H_k),\epsilon-z_k\bigr).
\end{aligned}
\end{equation}
Here, $v_\theta$ is the trainable video transformer and MSE denotes mean squared error. The proxy $c_k$, anchor $z_{\mathrm{ref}}$, and history $H_k$ remain clean conditions, and all target frames within a window share the same noise level $\tau$.
At inference, we keep the first-frame anchor $z_{\mathrm{ref}}$ fixed. We decode each 33-frame window as $\hat{V}_k=\decoder(\hat{z}_k)$ and use the same generated latents $\hat{z}_k$ to update the rolling memory $H_k$.

\subsection{Sim-to-real context transfer}
\label{subsec:method:agent-sim-to-real}
We use a VLM agent that interprets task instructions and plans robot actions~\cite{huang2023voxposer,liu2026simpact}. It first explores in simulation, then uses that experience during real execution.

\paragraph{Exploration in simulation.}
Given an image or video, we construct a physical scene $S$ as described in Sec.~\ref{subsec:method:build-simulate} and vary initial conditions, including object positions, orientations, and robot configurations. For each layout, we use an image generation model~\cite{openaiimagegeneration} to render the initial proxy views as real appearance references to synthesize the multi-view anchor $I_0$. Between trials, we reset the simulator state and video history $H$ and keep the agent's exploration context.

At each decision step $t$, the agent $\pi$ generates the next action segment $A_t$ given the task instruction $g$, current observations and feedback $O_t$, and exploration context $C_t$.
\begin{equation}
\label{eq:method:agent-exploration}
    \begin{aligned}
    A_t &= \pi(g,O_t,C_t), \\
    C_{t+1} &= \operatorname{Record}(C_t,A_t,O_{t+1}).
    \end{aligned}
\end{equation}
The physics engine executes $A_t$, and the video renderer produces the next multi-view feedback, following Eq.~(\ref{eq:method:overview}). The agent records which strategies worked or failed in its exploration context.

\begin{figure*}[!t]
  \centering
  \newcommand{\deformablecolumn}[2][204]{%
    \includegraphics[viewport=#2,clip,width=\dimexpr(\linewidth-16pt)*#1/1644\relax]{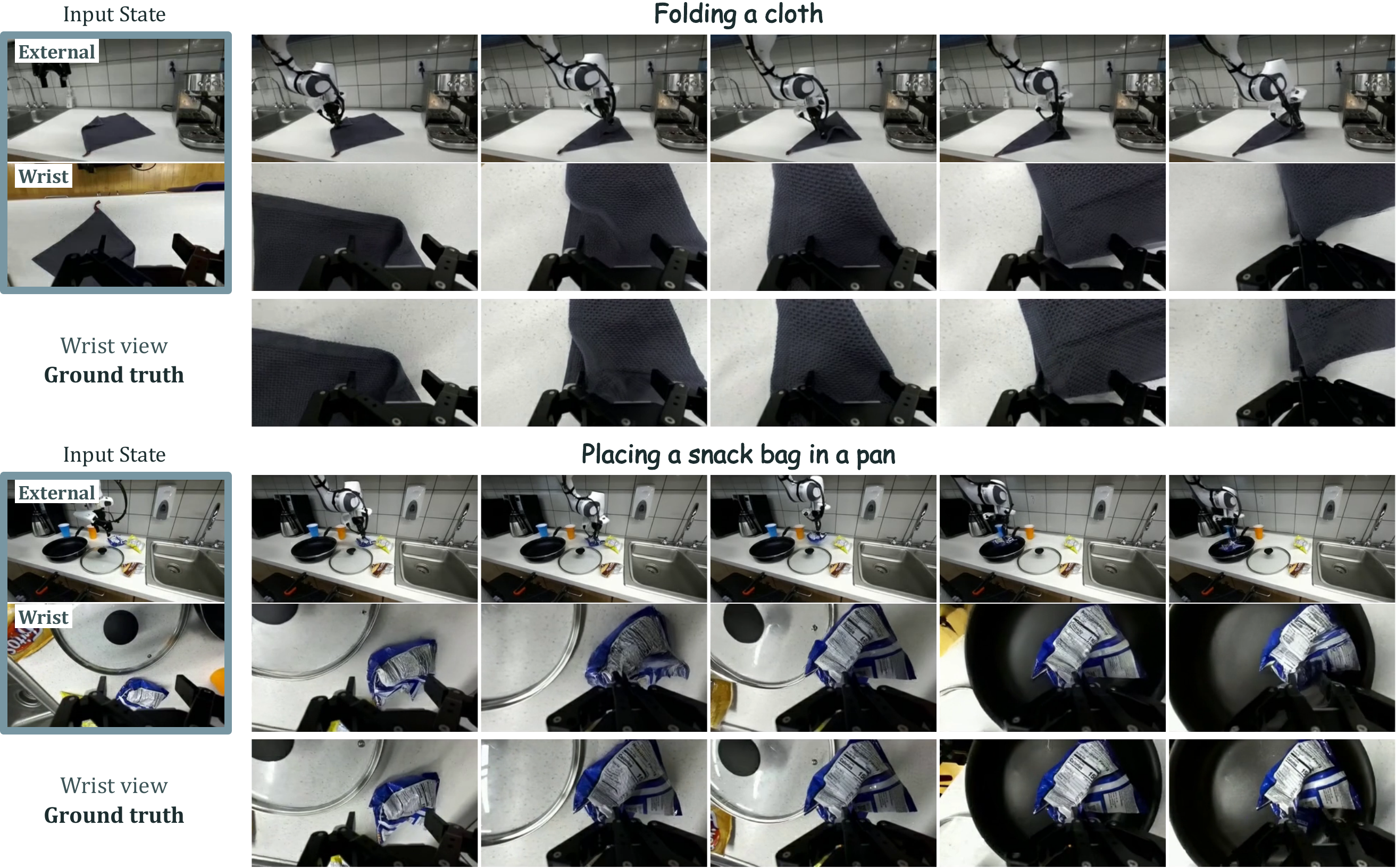}}
  \newcommand{\deformabletitle}[2][0pt]{%
    \raisebox{#1}[9.5pt][0pt]{\includegraphics[viewport=#2,clip,height=9.5pt]{figures/deformable-object-predictions-art.pdf}}}
  \begin{tabular}{@{}c@{\hspace{2pt}}c@{\hspace{1pt}}c@{\hspace{1pt}}c@{\hspace{8pt}}c@{\hspace{2pt}}c@{\hspace{1pt}}c@{\hspace{1pt}}c@{}}
    \deformabletitle[-0.35pt]{47 757.5 160 783} & \multicolumn{3}{@{}c@{\hspace{8pt}}}{\deformabletitle[-0.9pt]{586 755.5 748 781}}
    & \deformabletitle[-0.35pt]{47 360 160 385.5} & \multicolumn{3}{@{}c@{}}{\deformabletitle[-0.9pt]{522 357.5 814 383}} \\[-3.65pt]
    \deformablecolumn[210]{0 398 210 756} & \deformablecolumn{227.25 398 431.25 752}
    & \deformablecolumn{641.25 398 845.25 752} & \deformablecolumn{1055.25 398 1259.25 752}
    & \deformablecolumn[210]{0 0.5 210 358.5} & \deformablecolumn{227.25 0.5 431.25 354.5}
    & \deformablecolumn{641.25 0.5 845.25 354.5} & \deformablecolumn{1055.25 0.5 1259.25 354.5}
  \end{tabular}
  \par\vspace{1pt}
  \caption{\textbf{Multiview predictions for deformable-object manipulation.}
  The left panel shows the robot folding a cloth, and the right panel shows it placing a plastic snack bag in a pan. Each panel begins with the recorded input state in the outlined column. The next three columns show successive keyframes, with the predicted external and wrist views above the corresponding ground truth wrist view.}
  \label{fig:exp-qualitative-rollouts}
\end{figure*}

\begin{figure*}[!t]
  \centering
  \includegraphics[trim=0 0 0 32bp,clip,width=\textwidth]{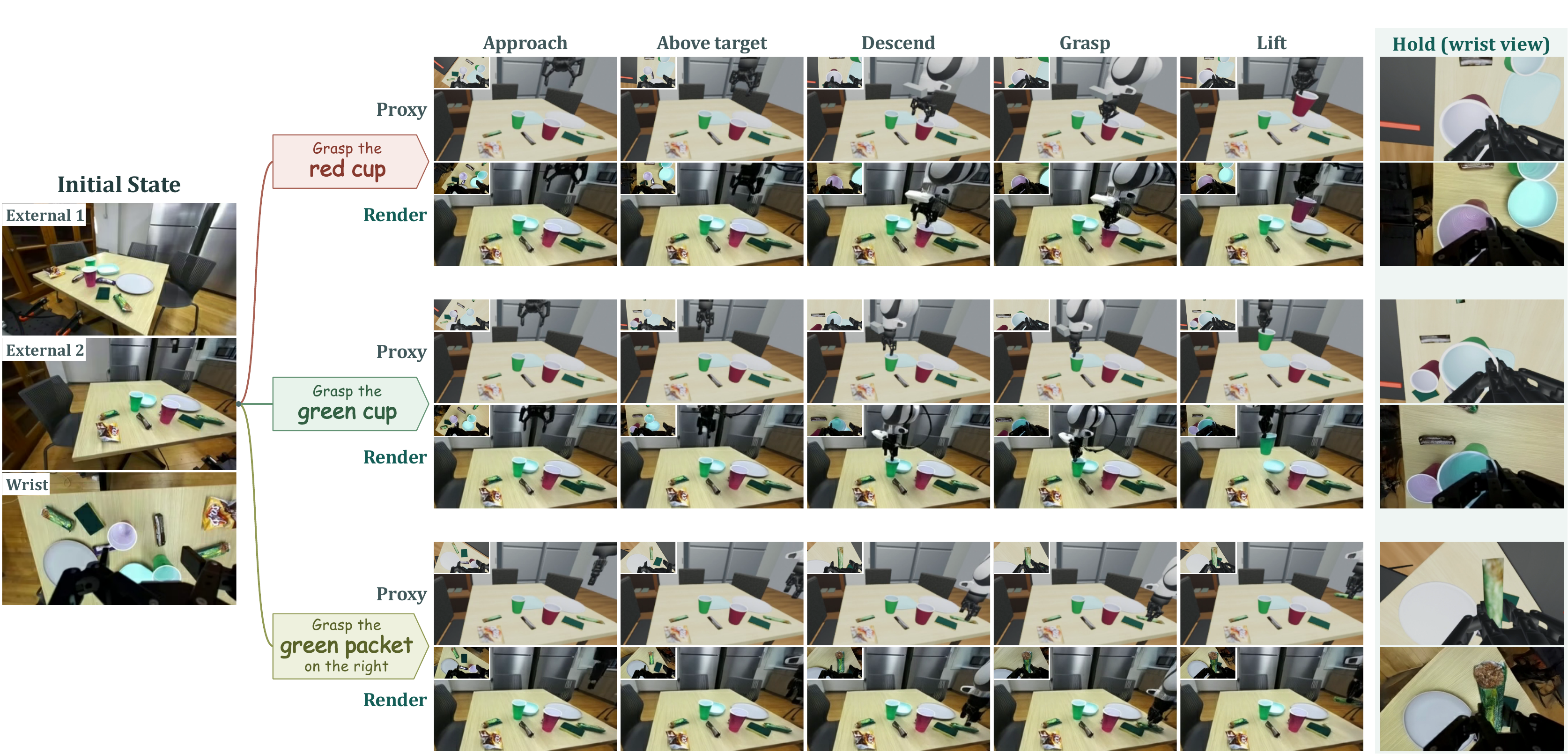}
  \par\vspace{1pt}
  \caption{\textbf{Different actions produce different grasps from the same initial state.}
  The left column shows the shared starting state from three cameras. Each arrow labels a grasp target. The three action sequences lift the red cup, the green cup, and the green snack packet on the right, respectively.
  Each pair shows the physics proxy above our predicted video. In the five columns from approach to lift, each frame shows an external view with a wrist-view inset in the upper left corner. The final column shows the held object from the wrist camera.}
  \label{fig:action-conditioned-grasps}
\end{figure*}

\paragraph{Context transfer to the real robot.}
On the real robot, the same agent starts with its simulation record $C$, including strategies that worked and ways to recover from failures. It generates each action segment from live feedback and its accumulated context.
\begin{equation}
\label{eq:method:agent-real-execution}
    C_0^{\mathrm{real}} = C, \qquad
    A_t^{\mathrm{real}} = \pi(g,O_t^{\mathrm{real}},C_t^{\mathrm{real}}).
\end{equation}
$O_t^{\mathrm{real}}$ contains current camera observations and robot feedback. After each segment, the agent records its action and the observed outcome as in Eq.~(\ref{eq:method:agent-exploration}). Section~\ref{subsec:agent-transfer-evaluation} compares execution with and without simulation context.

\section{Experiments}
\label{sec:experiments}
\subsection{Datasets and metrics}
\begin{table*}[t]
  \centering
  \renewcommand{\arraystretch}{1.1}
  \small
  \setlength{\tabcolsep}{1pt}
  \caption{\textbf{Quantitative comparisons.}
  We compare \methodname{} with GigaWorld, Ctrl-World, Wan2.2, and Cosmos on single-window and autoregressive video prediction in 191 test episodes.
  Models marked with \textsuperscript{A} use our MLP adapter to condition on robot actions.
  For each metric and prediction setting, the best score is \textbf{bold} and the
  second best is \underline{underlined}.}
  \label{tab:video-comparison}
  \newcommand{\scorewidth}{\dimexpr(\linewidth-62pt-6pt)/12-2\tabcolsep\relax}
  \newcommand{\scoreheadings}{%
    PSNR\,$\uparrow$ & SSIM\,$\uparrow$ & MSE\,$\downarrow$ & LPIPS\,$\downarrow$ &
    JEPA\par sim.\,$\uparrow$ & Traj.\par acc.\,$\uparrow$}
  \begin{tabular}{>{\raggedright\arraybackslash}m{\dimexpr62pt-2\tabcolsep\relax}
    *{6}{>{\centering\arraybackslash}m{\scorewidth}}
    !{\hspace{6pt}}*{6}{>{\centering\arraybackslash}m{\scorewidth}}}
    \toprule
    & \multicolumn{6}{c}{Single-window prediction} & \multicolumn{6}{c}{Autoregressive prediction} \\
    \cmidrule(lr){2-7}\cmidrule(lr){8-13}
    \multicolumn{1}{l}{\raisebox{.96em}[0pt][0pt]{Method}} & \scoreheadings & \scoreheadings \\
    \midrule
    GigaWorld~\cite{gigaworld2026roadmap} & 21.94 & 0.7695 & \underline{786.20} & 0.1118 & 0.7995 & 67.17
      & \underline{18.46} & \underline{0.6836} & \underline{1622.39} & \underline{0.2012} & \underline{0.8835} & 31.03 \\
    Ctrl-World~\cite{guo2026ctrlworld} & 21.51 & 0.7423 & 797.23 & 0.1363 & \textbf{0.8565} & 62.73
      & 17.99 & 0.6481 & 1721.65 & 0.2426 & 0.8452 & 38.78 \\
    Wan2.2\textsuperscript{A}~\cite{wan2025wan22} & 21.65 & 0.7669 & 843.87 & 0.1141 & 0.7908 & 81.43
      & 17.52 & 0.6321 & 1935.92 & 0.2517 & 0.8371 & 36.76 \\
    Cosmos\textsuperscript{A}~\cite{nvidia2025cosmospredict} & \underline{21.96} & \underline{0.7754} & 808.09 & \underline{0.1076} & \underline{0.8422} & \textbf{105.55}
      & 17.64 & 0.6367 & 1917.04 & 0.2481 & 0.8807 & \underline{40.80} \\
    \oursmodel{} & \textbf{23.87} & \textbf{0.8138} & \textbf{519.92} & \textbf{0.0896} & 0.8007 & \underline{99.25}
      & \textbf{20.49} & \textbf{0.7374} & \textbf{1130.74} & \textbf{0.1622} & \textbf{0.9022} & \textbf{54.99} \\
    \bottomrule
  \end{tabular}
  \vspace{4pt}
\end{table*}

\begin{figure*}[t]
  \centering
  \includegraphics[trim=0 4bp 0 6bp,clip,width=\textwidth]{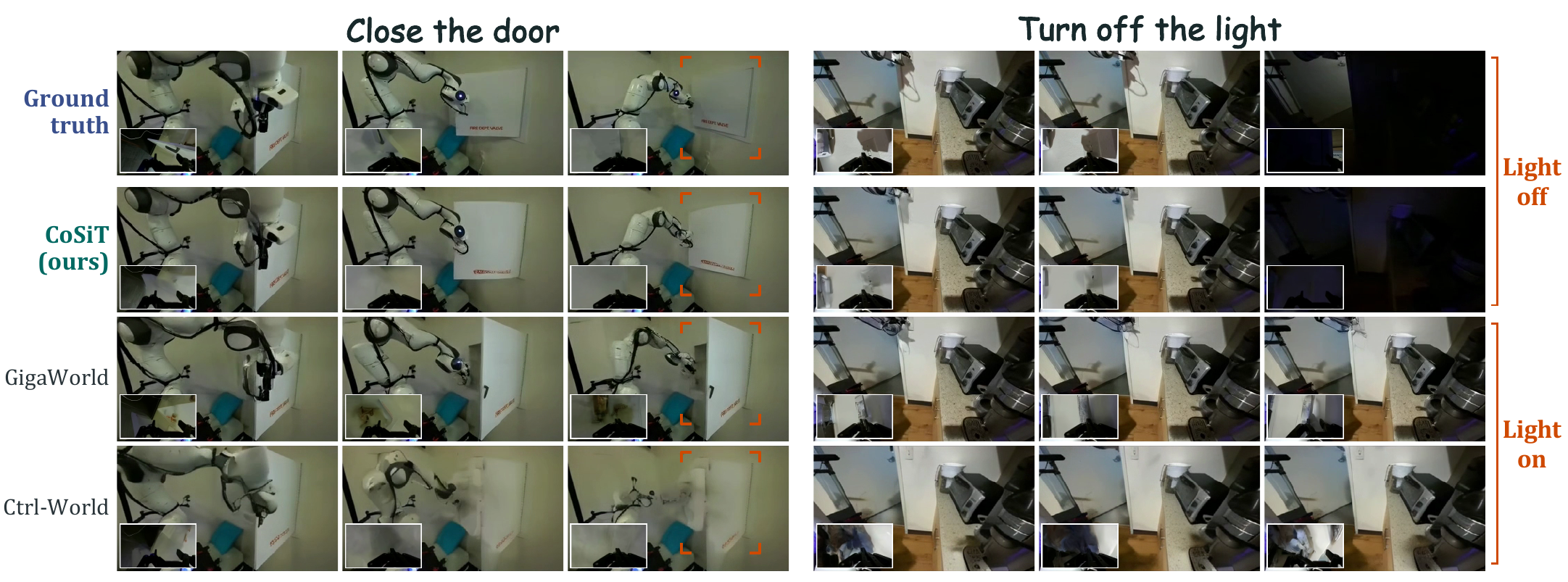}
  \par\vspace{-2pt}
  \caption{\textbf{Qualitative comparison with baselines.}
  The top row shows the real robot closing a door in the left panel and turning off a light in the right panel. Of the three methods shown, only \methodname{} reproduces both recorded outcomes in its autoregressive rollouts. GigaWorld and Ctrl-World predict that the door stays open and the light stays on. Figure~\ref{fig:suppl-rollout-baselines} in Appendix~\ref{app:video-metrics} shows the full comparison.}
  \label{fig:exp-comparison-with-baseline}
  \vspace{3pt}
\end{figure*}

\heading{Datasets}
We evaluate on paired DROID recordings~\cite{khazatsky2024droid} and their reconstructed videos (Sec.~\ref{sec:dataset}). Each episode provides two external views and one wrist view. We train on 3,753 episodes from 778 scene groups and test on 191 episodes from 41 separate groups.

\heading{Metrics}
We compare generated frames with the corresponding recorded frames using PSNR, SSIM~\cite{wang2004ssim}, MSE, and LPIPS~\cite{zhang2018perceptual}.
We also adapt two \mbox{metrics} from \mbox{WorldArena}~\cite{shang2026worldarena} for video-level evaluation.
\mbox{JEPA Similarity} compares the feature distributions of generated and recorded clips. Trajectory Accuracy \mbox{measures} how closely 2D robot trajectories in the generated videos match those visible in the recordings.
For each view, we compute JEPA Similarity over the full test set and average the other metrics by episode. We weight all three views~equally.

\subsection{Real-to-sim video prediction}
\label{subsec:comparison-with-baseline}
We initialize the \methodname{} video diffusion renderer with the same pretrained backbone used by GigaWorld and train it on all 3,753 training episodes.
We use an empty text prompt during training because the physical proxy video already shows how the robot and objects move.

\begin{table*}[t]
  \centering
  \footnotesize
  \setlength{\tabcolsep}{2pt}
  \renewcommand{\arraystretch}{1.32}
  \caption{\textbf{Real-robot execution with different sources of context.}
 Seg. counts completed arm moves and gripper actions. Time gives active execution time in seconds.
  \textbf{Bold} marks the lowest value for each task and metric, excluding the real-robot experience condition.}
  \label{tab:agent-sim-to-real}
  \begin{tabular*}{\textwidth}{@{\extracolsep{\fill}}l*{6}{>{\raggedleft\arraybackslash}p{15pt}>{\raggedleft\arraybackslash}p{20pt}}@{\hspace{18pt}}}
    \toprule
    & \multicolumn{2}{c}{\makebox[0pt]{No context}}
    & \multicolumn{2}{c}{\makebox[0pt]{GigaWorld}}
    & \multicolumn{2}{c}{\makebox[0pt]{Ctrl-World}}
    & \multicolumn{2}{c}{\makebox[0pt]{Physics engine}}
    & \multicolumn{2}{c}{\makebox[0pt]{\methodname{}}}
    & \multicolumn{2}{c}{\makebox[0pt]{Real-robot experience}} \\
    \cmidrule(lr){2-3}\cmidrule(lr){4-5}\cmidrule(lr){6-7}
    \cmidrule(lr){8-9}\cmidrule(lr){10-11}\cmidrule(l){12-13}
    Task & Seg. & Time
    & Seg. & Time
    & Seg. & Time
    & Seg. & Time
    & Seg. & Time
    & Seg. & Time \\
    \midrule
    1. Wipe spill with towel & 61 & 453.1
    & 58 & \textbf{295.6}
    & 150 & 818.2
    & 134 & 472.0
    & \textbf{15} & 302.0
    & 9 & 43.3 \\
    2. Place raccoon on mat & 15 & 132.8
    & 52 & 408.8
    & 41 & 395.1
    & 22 & 91.2
    & \textbf{8} & \textbf{58.2}
    & 11 & 50.8 \\
    3. Push box into gap & 24 & 270.2
    & 22 & 535.5
    & 44 & 347.3
    & 390 & 988.7
    & \textbf{8} & \textbf{170.8}
    & 5 & 74.8 \\
    4. Stand bottle upright & 21 & 173.1
    & 66 & 272.3
    & 27 & 182.6
    & 39 & 183.9
    & \textbf{15} & \textbf{90.1}
    & 7 & 34.0 \\
    \bottomrule
  \end{tabular*}
  \vspace{2pt}
\end{table*}

\begin{figure*}[t]
  \centering
  \includegraphics[width=\textwidth]{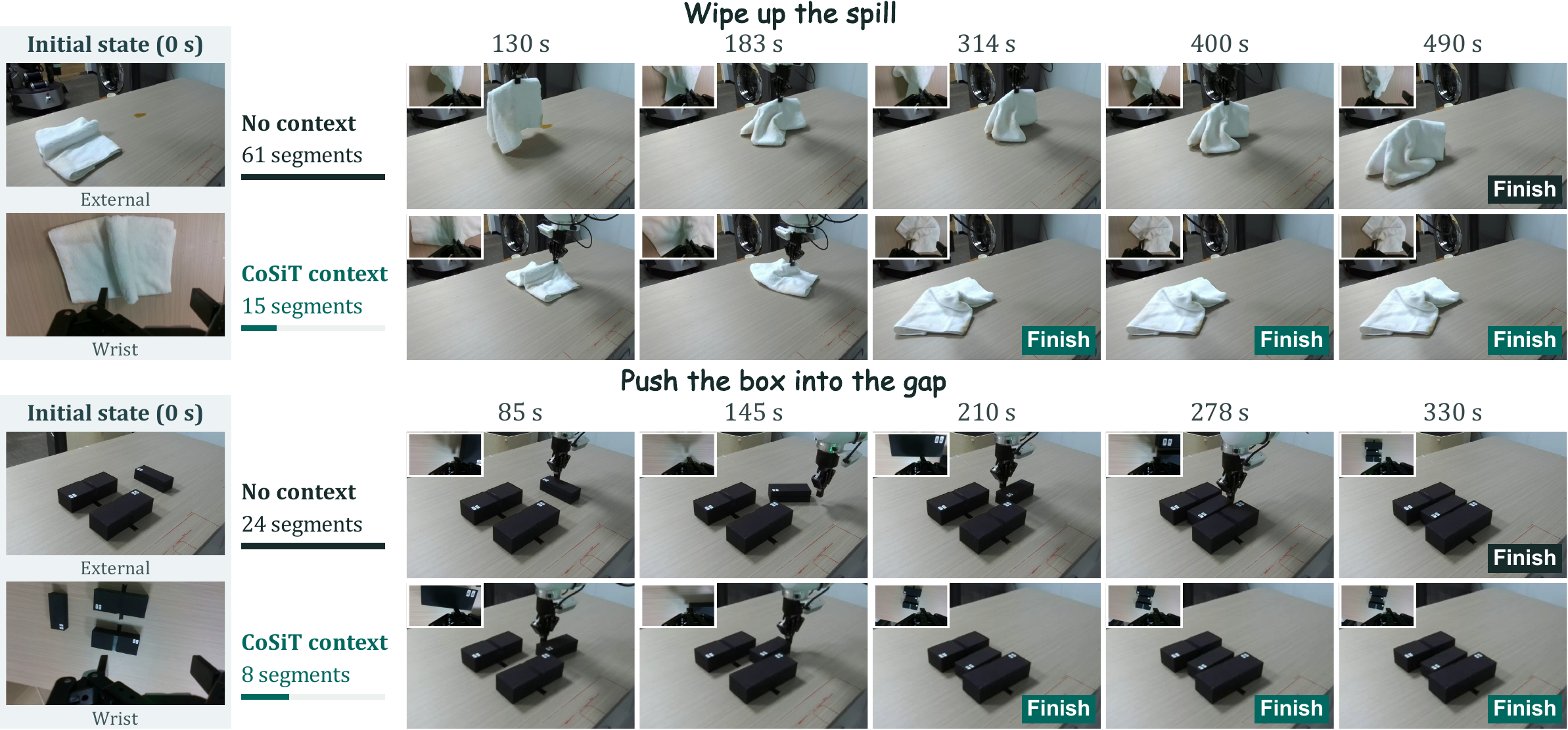}
  \par
  \caption{\textbf{Real-robot execution with and without \methodname{} exploration context.}
  The same policy runs without its simulation trial record in the upper row and with it in the lower row.
  Frames are aligned by elapsed video time.
  With the record, wiping takes 15 action segments instead of 61, and box pushing takes 8 instead of 24.
  The robot finishes wiping by 314\,s and pushing the box by 210\,s. Without the record, it is still moving the towel or box at those times.
 Figure~\ref{fig:suppl-real-robot-additional} in Appendix~\ref{app:sim-to-real-transfer} shows all four tasks.}
  \label{fig:real-robot-execution}
\end{figure*}

\heading{Results}
We test how well \methodname{} predicts shape changes in deformable objects. Figure~\ref{fig:exp-qualitative-rollouts} compares predictions with real recordings of cloth folding and snack bag placement in a pan. The predicted wrist view captures the cloth's main fold during the lift. For the snack bag, the prediction captures its crumpled outline as the gripper carries it into the pan.

To explore alternative strategies in simulation, an agent must be able to try different trajectories from the same starting scene. In Fig.~\ref{fig:action-conditioned-grasps}, we fix the initial robot and object poses and vary only the input trajectory. The three trajectories direct the gripper to lift the red cup, the green cup, or the green snack packet on the right. Across all three trajectories, \methodname{} faithfully reproduces the grasp outcomes computed by the physics engine while rendering each interaction in photorealistic detail.

\heading{Comparison with baselines}
We compare \methodname{} with GigaWorld~\cite{gigaworld2026roadmap}, Ctrl-World~\cite{guo2026ctrlworld}, Wan2.2~\cite{wan2025wan22}, and Cosmos~\cite{nvidia2025cosmospredict} on the same 191 test episodes.
We train the four baselines on episodes from the same training split, using the original DROID task instructions when available.
The Wan and Cosmos baselines lack native support for robot~\mbox{action} sequences, so we add an MLP adapter to each model.
All~five models use AdamW with an effective batch size of 128 and a peak learning rate of $2\times10^{-5}$.

\phantomsection
\label{subsec:long-horizon-rollout}
We compare all five models under two settings. In \emph{single-window prediction}, each model predicts one window using visual context from the recording. In \emph{autoregressive prediction}, it starts from the initial observation and uses its own predictions as history for the rest of the episode.

As shown in Table~\ref{tab:video-comparison}, \methodname{} achieves the best single-window scores on all four frame-level metrics (PSNR, SSIM, MSE, and LPIPS). Over full autoregressive rollouts, \methodname{} outperforms all four baselines on all six metrics. It gains 2.03\,dB in PSNR and reduces LPIPS by 19.4\% relative to GigaWorld, the strongest baseline on both metrics. Its Trajectory Accuracy reaches 54.99, compared with 40.80 for Cosmos, the strongest baseline on this metric.

For a qualitative comparison, Fig.~\ref{fig:exp-comparison-with-baseline} shows rollouts for two episodes in which the real robot turns off a light or closes a door. Only \methodname{} reproduces the room going dark after the robot operates the switch. All four baselines leave the light on. In the door-closing episode, \methodname{} reproduces the closed door seen in the final recorded frame, while the door remains open in both GigaWorld and Ctrl-World. Such errors reverse the apparent outcome of a real action and could lead an agent exploring in simulation to discard a trajectory that succeeds on the real robot. Figure~\ref{fig:suppl-rollout-baselines} in \mbox{Appendix~\ref{app:video-metrics}} compares all five methods.

\subsection{Sim-to-real transfer}
\label{subsec:agent-transfer-evaluation}

We vary the source of the trial record in Sec.~\ref{subsec:method:agent-sim-to-real} while keeping the policy fixed. We compare a run without a record to runs with records from four simulators. These include \methodname{}, GigaWorld~\cite{gigaworld2026roadmap}, Ctrl-World~\cite{guo2026ctrlworld}, and a physics engine with native MuJoCo rendering~\cite{todorov2012mujoco}. \mbox{Real-robot} \mbox{experience} serves as an upper-bound reference for simulation-based exploration. We count completed action segments and measure active execution time.

Table~\ref{tab:agent-sim-to-real} reports one deployment per condition for each of four tasks. The \methodname{} record reduced both measures on every task relative to no context. Across the four tasks, the segment count fell from 121 to 46 (62.0\% fewer), and total active time fell from 1,029.2\,s to 621.1\,s (39.7\% less).

Among simulated sources of context, \methodname{} yielded the fewest segments on all four tasks and the shortest execution time on three. On wiping, the policy with GigaWorld context was 6.4\,s faster but used 58 segments versus 15 with \methodname{}. With physics-engine context, the robot did not complete the box task.

With the \methodname{} record, the arm had withdrawn by 314\,s in wiping and 210\,s in box pushing (Fig.~\ref{fig:real-robot-execution}). Without a record, it was still moving the towel or box at those times. See Appendix~\ref{app:sim-to-real-transfer} for more results and analysis.

\subsection{\texorpdfstring{Ablation of proxy representations}{Ablation of proxy representations}}
\label{subsec:ablation-on-condition}
We vary only the renderer's proxy. \emph{Robot-only} shows only the robot trajectory, leaving the renderer to infer how objects respond. All four full-scene proxies show the reconstructed object motion and deformation. For example, they show whether a grasp lifts an object. They depict these interactions using proxy colors (\emph{RGB}), a uniform material (\emph{White}), depth maps (\emph{Depth}), or surface normals (\emph{Normal}).

On 191 test episodes, \emph{Robot-only} ranks last on all six metrics.
As shown in Table~\ref{tab:ablation-on-condition}, \emph{RGB} leads on all four frame-level metrics, reducing LPIPS by 10.4\% relative to \emph{Robot-only}. With \emph{White}, LPIPS falls from 0.1022 to 0.0945. This suggests that showing how objects respond to contact helps the renderer generate more physically accurate results even without object-specific colors or textures. Appendix~\ref{app:proxy-ablation} shows all five proxies and reports results for both prediction settings.

\begin{table}[!tbp]
  \centering
  \small
  \renewcommand{\arraystretch}{1.2}
  \setlength{\tabcolsep}{1.4pt}
  \setlength{\fboxsep}{0.7pt}
  \caption{\textbf{Ablation of the physical proxy.}
  All four proxies that show robot--object interactions outperform \emph{Robot-only} on all six metrics.
  \textbf{Bold}, \underline{underlining}, and \protect\proxyworst{gray shading} mark the best, second-best, and worst scores, respectively.}
  \label{tab:ablation-on-condition}
  \begin{tabular*}{\columnwidth}{@{\extracolsep{\fill}}lcccccc@{}}
    \toprule
    Proxy & PSNR $\uparrow$ & SSIM $\uparrow$ & MSE $\downarrow$ & LPIPS $\downarrow$ &
    \begin{tabular}[c]{@{}c@{}}JEPA\\sim. $\uparrow$\end{tabular} &
    \begin{tabular}[c]{@{}c@{}}Traj.\\acc. $\uparrow$\end{tabular} \\
    \midrule
    \singlewindowproxyrows
    \bottomrule
  \end{tabular*}
\end{table}

\section{Conclusion}

\label{sec:conclusion}

We present \methodname{}, a real-to-sim-to-real framework in which a policy tests strategies in simulation and uses its trial record on the real robot.
A vision-language agent constructs a scene from real observations. A physics engine simulates how objects respond to robot actions, and a video diffusion renderer shows the outcomes in photorealistic video.
On full autoregressive rollouts, \methodname{} outperforms all four baselines on all six metrics.
Over four real-robot tasks, giving the same fixed policy its trial record reduced the total number of action segments by 62.0\% and total active execution time by 39.7\% compared with runs without the record.

\FloatBarrier
{\small
  \bibliographystyle{ieeenat_fullname}
  \bibliography{main}
}
\flushcolsend
\clearpage
\raggedcolsend
\appendix
\patchcmd{\maketitlesupplementary}{\vspace{0.5em}}{\vspace{0.25em}}{}{}
\patchcmd{\maketitlesupplementary}{\vspace{1.0em}}{\vspace{0.6em}}{}{}
\maketitlesupplementary
\pdfbookmark[0]{Supplementary Material}{appendix-start}
\section{Sim-to-real transfer}
\label{app:sim-to-real-transfer}
\begin{figure*}[!t]
  \centering
  \includegraphics[width=\textwidth]{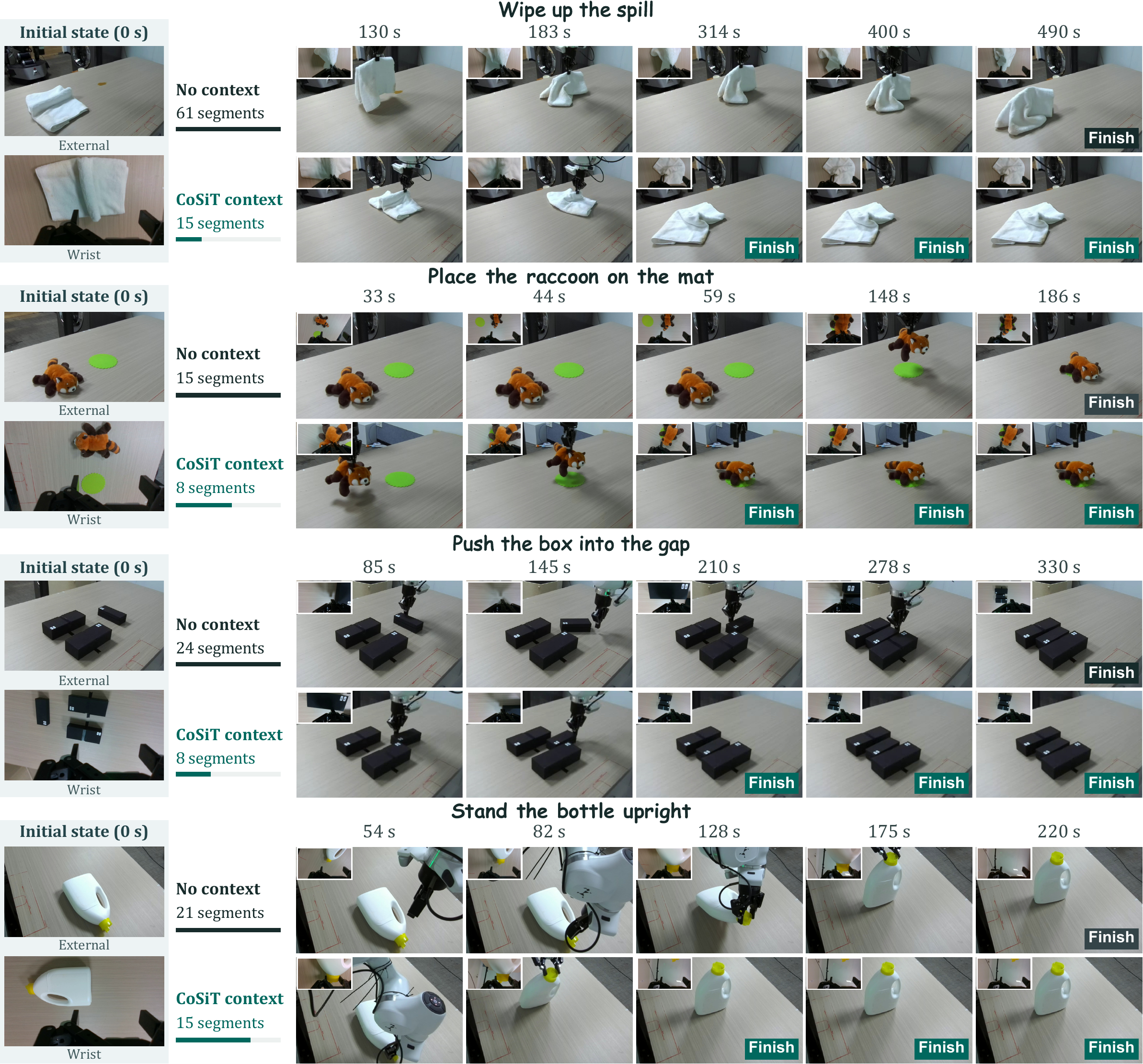}
  \par\vspace{-4pt}
  \caption{\textbf{Real-robot execution with and without \methodname{} exploration context.}
  For each task, the upper row shows the policy without its simulation trial record, and the lower row shows the same policy with it.
  Frames are aligned by elapsed video time; \emph{Finish} marks task completion.
  With the record, all four tasks require fewer action segments.}
  \label{fig:suppl-real-robot-additional}
  \vspace{-3pt}
\end{figure*}

Section~\ref{subsec:agent-transfer-evaluation} compares how efficiently the same policy acts on the real robot after exploring in different environments. Here we examine how the feedback in each environment shapes the trial record. Figure~\ref{fig:suppl-real-robot-additional} extends Figure~\ref{fig:real-robot-execution} with raccoon placement and bottle uprighting. On all four tasks, the policy uses fewer action segments with its \methodname{} record than without it.

\paragraph{Comparing exploration environments.}
Table~\ref{tab:agent-sim-to-real} compares real-robot execution after exploration in \methodname{}, GigaWorld~\cite{gigaworld2026roadmap}, Ctrl-World~\cite{guo2026ctrlworld}, and physics-engine simulation with native MuJoCo rendering~\cite{todorov2012mujoco}. The two video world models generate observations from action conditions without an explicit physical proxy. The physics-engine baseline models contact and object motion but uses the simulator's native RGB observations, without photorealistic video rendering. These comparisons probe the roles of physical and visual fidelity in producing useful trial records. We also include real-robot experience as an upper-bound reference. During deployment, the agent combines its available context with live RGB observations.

\paragraph{Video world model context.}
As shown in Table~\ref{tab:agent-sim-to-real}, video-model context increases the total segment count across the four tasks from 121 without context to 198 with GigaWorld and 262 with Ctrl-World. Execution time is also higher in every comparison except GigaWorld on wiping. The deployment logs show incremental approaches, test lifts, and repeated alignment checks. These extra movements and corrections increase execution cost, suggesting that exploration in these video models can make the agent more cautious during real-world execution.

\begin{figure*}[!tp]
  \centering
  \includegraphics[width=\textwidth]{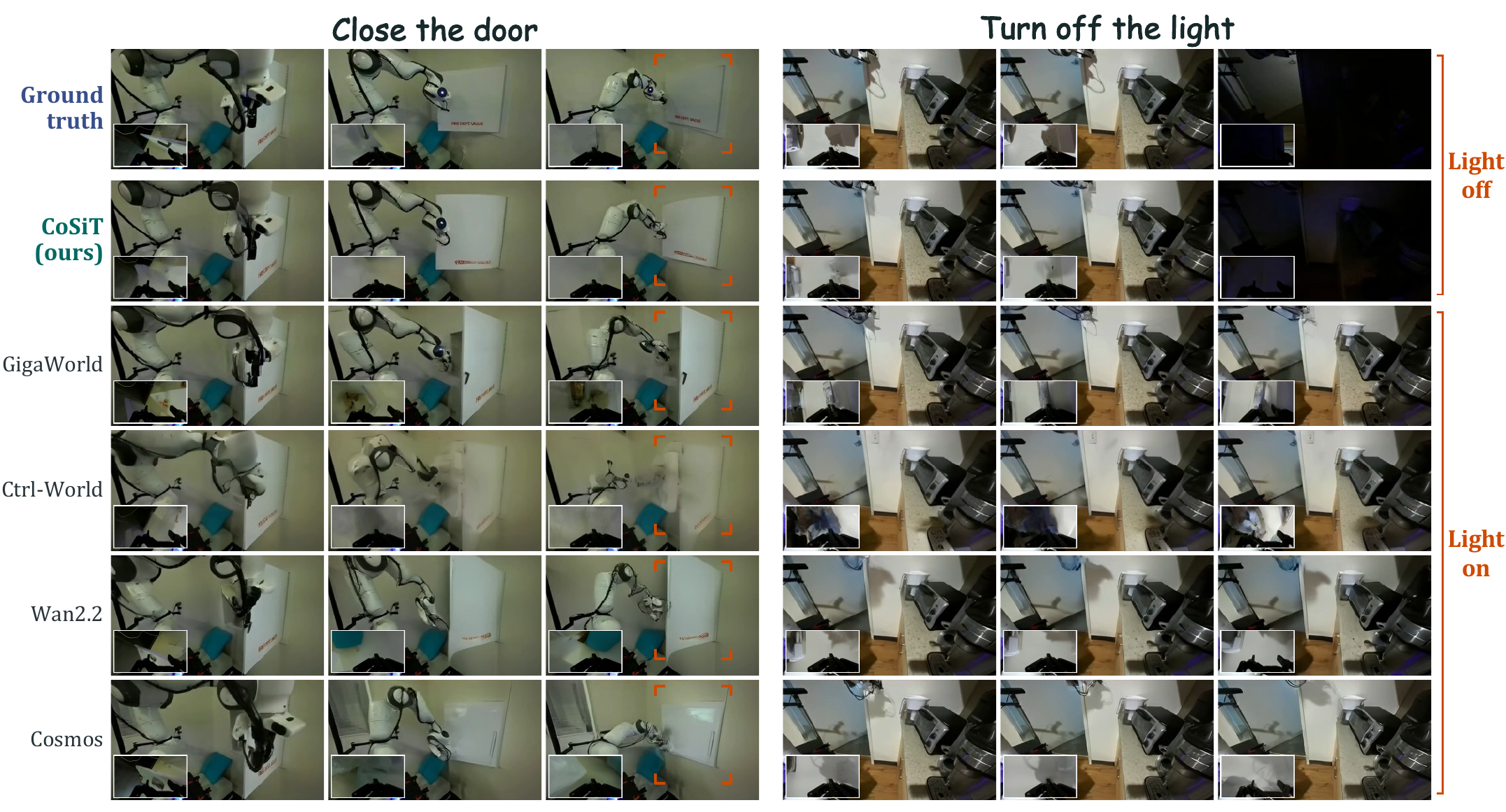}
  \par\vspace{-4pt}
  \caption{\textbf{Full comparison of autoregressive predictions.}
  This figure extends Figure~\ref{fig:exp-comparison-with-baseline} to all four baselines.
  The top row shows the recorded observations. The left panel shows the door-closing episode at 4.0, 8.0, and 11.6\,s, with orange corner marks highlighting the door in the final frames. The right panel shows the light-switch episode at 6.0, 11.6, and 17.6\,s, with brackets indicating the final light state. Each inset shows the synchronized wrist view.}
  \label{fig:suppl-rollout-baselines}
  \vspace{-4pt}
\end{figure*}

A key failure mode is unreliable feedback about action outcomes. Without an explicit physical proxy to constrain object responses, the video models can produce implausible interactions and accumulate visual drift. In the exploration records, Ctrl-World predicts bent or merged rigid boxes, detached bottle caps, and stretched bottle bodies; GigaWorld's box-pushing rollouts exhibit scene drift and inconsistent object identities. Figure~\ref{fig:suppl-rollout-baselines} illustrates similar errors in action outcomes. Such predictions can make potentially effective strategies appear unsuccessful, so the trial record may conflate simulator failure with policy failure. This misleading experience can discourage direct execution and prompt additional checks and corrective actions.

These video interfaces also lack an explicit scene state for directly changing robot and object poses together. \mbox{Exploring} a new layout requires consistent initial observations, whereas \methodname{} can vary initial states in its reconstructed physical scene.

\paragraph{Physics-engine context.}
As shown in Table~\ref{tab:agent-sim-to-real}, physics-engine context uses more segments and time than \methodname{} on every task. Relative to no context, it increases segments on all four tasks and execution time on three; only raccoon placement becomes faster. The box-pushing run terminates without completing the task. Thus, physically simulated experience does not consistently improve \mbox{real-world execution.}

Exploration nevertheless finds successful strategies, including grasping deeper around the bottle neck, lifting, and turning it upright. Real execution still requires renewed alignment and grasp adjustment. Differences between simulator images and camera observations can make it harder to recognize contact points and object states. Errors in the physical model and differences in control may also limit transfer. For example, the policy used 39 segments to stand the bottle upright after physics-engine exploration, compared with 15 after exploring in \methodname{}.

\paragraph{Real-robot experience as a reference.}
The policy uses its own trial records from multiple runs on the real robot in the same environment. This condition avoids the simulation-to-real gap and serves as an upper-bound reference for simulation-based exploration. It achieves the lowest aggregate cost, with 32 segments and 202.9\,s across four tasks, and the shortest execution time on each task. However, acquiring this experience requires real robot trials and manual scene resets, adding time and labor costs excluded from the reported execution times. Each new initial state requires physically rearranging the scene, and each failed attempt may require another manual reset. These costs limit the scalability of real-world exploration, motivating simulation that combines physical fidelity with photorealistic observations. Once reconstructed, a simulated scene can be reused to test alternative strategies and vary robot and object initial states before real deployment, without repeated physical scene resets.

\section{Real-to-sim evaluation}
\label{app:video-metrics}

\paragraph{Evaluation frames.}
Source recordings run at 15 fps. Single-window evaluation uses 33-frame windows starting every 16 frames, plus a final window ending at the last source frame, with recorded visual history. For the four frame metrics, a window starting at zero-based frame $s$ is scored at $3\lfloor s/3\rfloor+6j$ for $j=1,\ldots,4$, retaining only valid timestamps within the window. Autoregressive evaluation uses generated history and scores source frames $6,12,18$,~and so on.

\paragraph{Frame metrics.}
We compute PSNR, SSIM~\cite{wang2004ssim}, MSE, and LPIPS~\cite{zhang2018perceptual} from matching lossless RGB frames, cropped to $320\times180$ pixels per view to remove padding. MSE uses values in $[0,255]$, PSNR is computed per frame in dB, and LPIPS v0.1 uses AlexNet~\cite{krizhevsky2012imagenet}. We average scored frames within each episode, then give equal weight to all 191 episodes.

\paragraph{Video metrics.}
We adapt WorldArena~\cite{shang2026worldarena}, preserving each method's native frame rate and source timestamps. \emph{JEPA Similarity} compares the feature distributions of generated and real videos. For each camera view, we compute their maximum mean discrepancy $\mathrm{MMD}$ across all test episodes. We convert this difference into the score $\exp(-40\,\mathrm{MMD})$, so higher scores indicate greater similarity. Features use V-JEPA ViT-H/16~\cite{bardes2024revisiting} with the Something-Something V2 attentive probe~\cite{goyal2017something,luo2025jedi}. We uniformly sample 16 frames per window or complete rollout, repeating the final frame for shorter \mbox{sequences.} \mbox{MMD compares}~\mbox{generated} and recorded features using $k(x,y)=(x^\top y/d)^2$, where $d$ is the feature dimension, including diagonal terms. \emph{Trajectory Accuracy} compares temporally aligned 2D robot tracks extracted with SAM3~\cite{carion2025sam3}. Coordinates are normalized by image width and height. The score is the reciprocal of the mean \mbox{FastDTW}~\cite{salvador2007fastdtw} Euclidean path cost, with a denominator floor of $10^{-8}$. We exclude reference tracks with fewer than two detections or less than 10\% coverage, and assign zero when an observable reference has no predicted track. We average valid windows within each episode, then average episodes with valid tracks; wrist-view coverage is lower than external-view coverage.
For all six metrics, we average the unrounded scores of the two external views and the wrist view with equal weight.

\begin{figure*}[t]
  \centering
  \includegraphics[width=\textwidth]{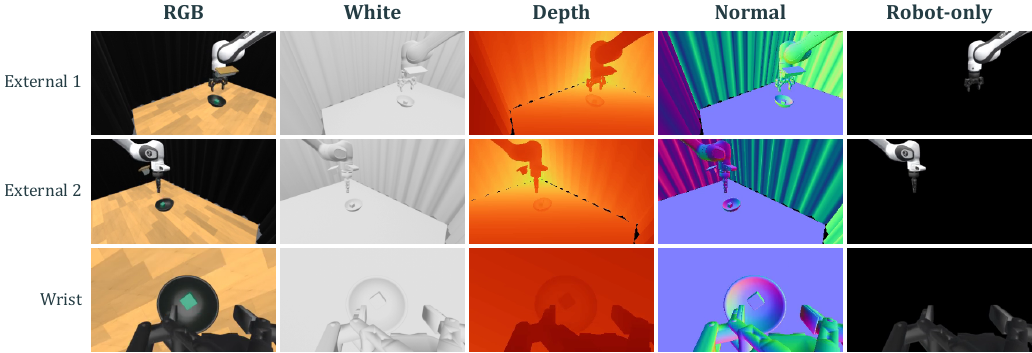}
  \par\vspace{-2pt}
  \caption{\textbf{Five proxy representations of the same scene.}
  All columns show the same instant from two external cameras and the wrist camera, after a green cube is placed in a black bowl.
  RGB, White, Depth, and Normal preserve the full scene, while Robot-only retains only the arm and gripper.}
  \label{fig:suppl-proxy-representations}
\end{figure*}

\begin{table*}[!t]
  \centering
  \small
  \setlength{\tabcolsep}{4pt}
  \setlength{\fboxsep}{1.2pt}
  \caption{\textbf{Effect of proxy conditioning on single-window and autoregressive video prediction.}
  Scores give equal weight to the two external views and the wrist view on 191 test episodes.
  Within each prediction setting, \textbf{bold}, \underline{underlining}, and \protect\proxyworst{gray shading} mark the best, second-best, and worst scores in each column.}
  \label{tab:suppl-proxy-conditioning}
  \vspace{-2pt}
  \begin{tabular*}{\linewidth}{@{\extracolsep{\fill}}lcccccc@{}}
    \toprule
    Proxy & PSNR $\uparrow$ & SSIM $\uparrow$ & MSE $\downarrow$ & LPIPS $\downarrow$ &
    \begin{tabular}[c]{@{}c@{}}JEPA\\Similarity $\uparrow$\end{tabular} &
    \begin{tabular}[c]{@{}c@{}}Trajectory\\Accuracy $\uparrow$\end{tabular} \\
    \midrule
    \multicolumn{7}{l}{\textit{Single-window prediction}} \\
    \singlewindowproxyrows
    \midrule
    \multicolumn{7}{l}{\textit{Autoregressive prediction}} \\
    RGB & \textbf{19.89} & \textbf{0.7184} & \textbf{1278.64} & \textbf{0.1698} & 0.9021 & \underline{49.61} \\
    White & 19.76 & 0.7145 & 1337.14 & 0.1747 & \underline{0.9029} & \textbf{50.44} \\
    Depth & \underline{19.85} & 0.7165 & \underline{1290.44} & 0.1720 & \textbf{0.9051} & 44.83 \\
    Normal & 19.80 & \underline{0.7180} & 1309.19 & \underline{0.1709} & 0.9014 & 46.43 \\
    Robot-only & \proxyworst{19.42} & \proxyworst{0.7069} & \proxyworst{1472.58} & \proxyworst{0.1861} & \proxyworst{0.8928} & \proxyworst{40.38} \\
    \bottomrule
  \end{tabular*}
  \vspace{4pt}
\end{table*}

\vspace{-3pt}
\paragraph{Qualitative comparison.}

Figure~\ref{fig:suppl-rollout-baselines} extends Figure~\ref{fig:exp-comparison-with-baseline} in Sec.~\ref{subsec:comparison-with-baseline}. It adds Wan2.2~\cite{wan2025wan22} and Cosmos~\cite{nvidia2025cosmospredict} to the comparison of \methodname{}, GigaWorld~\cite{gigaworld2026roadmap}, and Ctrl-World~\cite{guo2026ctrlworld}. All methods are shown on the same door-closing and light-switch episodes at matched timestamps. The top row provides the recorded reference, and each inset shows the synchronized wrist view. Predictions use generated history throughout the autoregressive rollout.

In the door-closing episode, \methodname{} reproduces the closed door in the final recording, whereas GigaWorld and \mbox{Ctrl-World} leave it open. In the light-switch episode, only~\methodname{} reproduces the room becoming dark after the robot operates the switch; all four baselines leave the light on. These examples illustrate the importance of preserving action outcomes during simulation-based exploration. If a successful action is rendered as a failure, an agent may discard a strategy that works on the real robot.

\section{Ablation of proxy representations}
\label{app:proxy-ablation}
This section supplements Sec.~\ref{subsec:ablation-on-condition} and Table~\ref{tab:ablation-on-condition} with proxy visualizations and results for both prediction settings. We vary only the renderer's proxy to test whether explicitly showing object responses improves video prediction beyond conditioning on robot motion alone.

Figure~\ref{fig:suppl-proxy-representations} compares the five representations at the same instant, after a green cube is placed in a black bowl. Columns show different proxies; rows show two external views and the wrist view. \emph{RGB} retains proxy colors, \emph{White} uses a uniform material, \emph{Depth} encodes distance from the camera, and \emph{Normal} encodes surface orientation. These four full-scene proxy videos preserve object geometry and reconstructed motion and deformation. \emph{Robot-only} retains only the arm and gripper, removing the objects and background. It therefore provides the robot trajectory but leaves the renderer to infer the objects' responses.

Table~\ref{tab:suppl-proxy-conditioning} reports all six metrics on the same 191 test episodes, with equal weight for the three views. \mbox{Single-window} prediction uses recorded visual history, whereas full autoregressive prediction uses the renderer's generated history after the initial observation. Metric definitions and temporal alignment follow Sec.~\ref{app:video-metrics}.

All four full-scene proxies outperform \emph{Robot-only} on every metric in both settings. \emph{RGB} leads on the four frame-level metrics, reducing LPIPS by 10.4\% for single-window prediction and 8.8\% for autoregressive prediction relative to \emph{Robot-only}. \emph{White} also reduces LPIPS from 0.1022 to 0.0945 and from 0.1861 to 0.1747, respectively. This suggests that explicitly showing object responses helps even without object-specific colors or textures. The video-level rankings vary: \emph{Normal} gives the best single-window \mbox{Trajectory Accuracy}, while \emph{Depth} and \emph{White} lead in autoregressive \mbox{JEPA Similarity} and \mbox{Trajectory Accuracy}, respectively. Thus, no representation is best on every metric, but including object information consistently improves prediction over robot motion alone.

\section{\texorpdfstring{Data construction}{Data construction}}
\label{app:data-construction}

\paragraph{Inputs and scene organization.}
For each DROID~\cite{khazatsky2024droid} scene group, the VLM agent receives synchronized recordings from two external cameras and one wrist camera, measured joint and gripper states, the Franka URDF and meshes, and episode-specific camera calibration. It first inspects frames from all three views to establish the workspace layout and object identities. It writes a Blender~\cite{Blender} reconstruction script and stores one scene per episode in a shared Blender file. Static geometry can be reused within a group, while object states, animation, and cameras remain specific to each episode.

\paragraph{Robot and object motion.}
The imported URDF supplies the robot's kinematic structure. We apply the recorded joint positions and gripper states at their source timestamps, respecting joint ordering and tool transforms. The agent estimates object poses and deformations from the synchronized recordings and encodes them as animation trajectories. Temporal interpolation connects observed states, and grasp-relative constraints maintain the object's relation to the gripper during holding segments. The reconstruction follows the observed interaction, including missed grasps, releases, and drops, even when the task instruction describes a successful outcome. These recorded-motion reconstructions provide paired supervision for the video renderer; object motion during policy exploration is computed by the physics engine described in Sec.~\ref{subsec:method:build-simulate}.

\vspace{-2pt}
\paragraph{Cameras and temporal alignment.}
Each episode uses its corresponding camera intrinsics and extrinsics. Fixed cameras retain their calibrated poses, and the wrist camera follows the recorded robot motion. Intrinsics are adjusted to the output resolution, and the same animated scene is rendered from all three views. Episode frame $t$, indexed from zero, maps to Blender frame $t+1$. We preserve the source frame count, resolution, and frame rate so that each rendered frame has a corresponding real observation.

\vspace{-2pt}
\paragraph{Verification and revision.}
For every episode, we render three replay videos and three synchronized real--replay comparisons. Automated checks decode the complete videos and verify their frame counts, dimensions, and frame rates. The agent inspects the encoded comparisons at initial, intermediate, and final times in all views and revises visible geometry or motion discrepancies. The resulting pairs then undergo the interaction screening described below.

\begingroup

\vspace{-3pt}
\section{Data curation}
\label{app:data-curation}

Data curation consists of two stages: coarse screening and interaction scoring.

\vspace{-3pt}
\paragraph{Coarse screening.}
We first manually review a subset of real--simulated video pairs and provide the VLM agent with examples and reasons for rejection. The agent derives screening rules from these examples and applies them to the remaining data to identify clear reconstruction errors. After scene-level review and group exclusions, the agent samples 25 timestamps uniformly across each remaining episode and nine within its final two seconds. It removes duplicate timestamps, inspects all three views, and checks additional frames around suspected mismatches. Rejection rules cover missing grippers, incorrect grasp relations, and mismatched releases or drops. A rejection based on repeated observations requires at least three distinct observations spanning 0.2 seconds or more, with the target's identity and visibility verified. We exclude confirmed violations and flag \mbox{ambiguous} cases for human review.

\paragraph{Interaction scoring.}
For visible interactions in the remaining pairs, we compute three diagnostic errors. Lower values indicate closer agreement between the real and \mbox{simulated videos.}

\emph{Event-timing error} measures how early or late the same event occurs in simulation. We match events by type and target object. For each matched event $e$, let $\tau_e$ be the midpoint of its annotated time interval in milliseconds. We report the largest absolute time difference:
\begin{equation}
    E_{\mathrm{time}} = \max_e
    \left|\tau_e^{\mathrm{sim}}-\tau_e^{\mathrm{real}}\right|.
\end{equation}

\emph{Gripper--object relative-position error} measures whether the object is in the same position relative to the gripper. Let $\mathbf{r}_t$ be the 2D displacement from the midpoint between the two finger-pad reference points to the object's reference point in frame $t$. We compare these displacements at corresponding timestamps:
\begin{equation}
    E_{\mathrm{pos}} = \frac{1}{D} Q_{95}\!\left(
    \left\|\mathbf{r}_t^{\mathrm{sim}}-\mathbf{r}_t^{\mathrm{real}}\right\|_2
    \right).
\end{equation}

\emph{Holding-motion coupling error} measures whether the object moves with the gripper in the same way. We compute the change in relative position, $\Delta\mathbf{r}_t=\mathbf{r}_{t+3}-\mathbf{r}_t$, over 0.2 seconds at 15 fps. Within holding segments identified in the real video, we compare these changes:
\begin{equation}
    E_{\mathrm{cpl}} = \frac{1}{D} Q_{95}\!\left(
    \left\|\Delta\mathbf{r}_t^{\mathrm{sim}}-\Delta\mathbf{r}_t^{\mathrm{real}}\right\|_2
    \right).
\end{equation}

For both spatial errors, $Q_{95}$ denotes the 95th percentile over valid corresponding observations, computed separately for each camera view. The fixed object diameter $D$, measured in the real image for that view, normalizes errors by object size. We separately record missing events, unobservable reference points, measurement coverage, and event-timing uncertainty.
\par
\endgroup

\section{Limitations}

\label{sec:limitations}

Although \methodname{} improves overall execution efficiency over context from video world models and physics-engine simulation, a gap remains relative to real-robot experience in Table~\ref{tab:agent-sim-to-real}. Estimated physical parameters can differ from their real-world values, leading to inaccurate simulated interactions and limiting transfer. Future work could use a differentiable neural simulator to refine these parameters by minimizing a reconstruction loss against reference videos. The video renderer also occasionally hallucinates visual details or object states, which can distort the feedback available to the agent. We plan to investigate stronger video backbones to reduce these hallucinations and improve the reliability of simulated observations.

\end{document}